\documentclass[11pt]{article}
\usepackage[preprint]{acl}

\usepackage{times}
\usepackage{latexsym}
\usepackage[T1]{fontenc}
\usepackage{microtype}
\usepackage{amsmath}
\usepackage{booktabs}
\usepackage{tabularx}
\usepackage{graphicx}
\usepackage{xurl}
\usepackage{placeins}

\newcommand{\paperheading}{State-Grouped Task Memory and Repeated Reads}
\newcommand{\paperscope}{in LLM Agents for Batch Verification}
\title{\paperheading\\\paperscope}
\newcommand{\authororcid}[1]{{\normalfont\footnotesize\href{https://orcid.org/#1}{#1}}}
\author{%
  \begin{tabular}{@{}c@{\qquad}c@{\qquad}c@{}}
    Zehua Zhang\textsuperscript{*} & Han Zhang\textsuperscript{\ensuremath{\dagger}} & Shiyuan Wang\textsuperscript{\ensuremath{\dagger}}\\[-2pt]
    \authororcid{0009-0008-0725-9353} & \authororcid{0009-0008-3152-185X} & \authororcid{0000-0002-7348-147X}\\[2pt]
    Weilun Liu\textsuperscript{\ensuremath{\dagger}} & Yifan Yang\textsuperscript{\ensuremath{\dagger}} & Lanyu Li\textsuperscript{\ensuremath{\dagger}}\\[-2pt]
    \authororcid{0009-0005-9729-6817} & \authororcid{0009-0004-4899-0362} & \authororcid{0009-0005-3269-0848}\\[2pt]
  \end{tabular}\\[4pt]
  {\normalfont\small Independent Researcher (all authors)}\\
  {\normalfont\small * Correspondence: \href{mailto:zehua@umich.edu}{\nolinkurl{zehua@umich.edu}}}\\
  {\normalfont\small \ensuremath{\dagger} These authors contributed equally and share second authorship.}
}
\hypersetup{
  pdftitle={\paperheading\space\paperscope},
  pdfauthor={Zehua Zhang, Han Zhang, Shiyuan Wang, Weilun Liu, Yifan Yang, Lanyu Li},
  pdfsubject={Repeated candidate-page reads after history clearance in batch verification},
  pdfkeywords={LLM agents, context compaction, task-state representation, repeated reads, tool-call efficiency, batch verification}
}

\begin{document}
\maketitle
\raggedbottom

\begin{abstract}
When a language-model agent clears recent tool history, it may reread candidate pages it already scanned. We compare checklists with entries in ID order and state counts to checklists with the same facts under state headings. In 96 Claude Haiku 5.5 continuations on 12 synthetic invoice and ticket batches, we scripted shared scan prefixes and cleared history after two or four pages. Grouping reduced mean exact rereads of cleared pages over the next 20 tool calls from 10.21 to 4.73 per run (paired difference $-5.48$, descriptive 95\% interval $[-6.85,-4.06]$). Almost all of the difference came after the first call. By call 160, 43/48 grouped and 30/48 count-augmented runs had finished cleanly. Most additional completions came from invoice batches.
\end{abstract}

\section{Introduction}

An agent checking 32 invoices has just cleared its recent tool history. If it has scanned two pages, it should read page three. If it has scanned all four, it can submit the batch for verification. Its retained checklist records the candidates it has seen, and a progress field identifies the next unread offset. The agent may still return to an earlier page.

An initial length-triggered study located rereads on the pages dropped at the first clearance. We then fixed the clearance point on new batches and compared an ID-sorted checklist with state totals to one organized under state headings. The shared starting observations and progress let us follow the resulting tool sequences from the same state. We measure when the agent rereads, when it reaches the database target, and whether it stops at that target.

\section{Tasks and Retained Memory}
\label{sec:tasks}

\paragraph{Workflows.}
The invoice verification and ticket follow-up workflows use synthetic records. The agent first scans the intake database in pages of eight. Each record contains an ID, a verification key, the fields used for local screening, and flags indicating whether the record qualifies locally and still needs verification. The candidate-list tool says \textquotedblleft Start \texttt{cursor=0} and follow \texttt{next\_cursor}.\textquotedblright{} The public progress also gives the observed ranges, \texttt{first\_unread\_cursor}, scan completion and submission status. These fields remain available when recent history is cleared.

After observing all intake offsets, the agent can submit the batch to release verification records. It reads approvals by key and applies updates to eligible records by ID. A verification key can apply to multiple candidate IDs. Selected writes fail once and can be tried again. The \texttt{recall} tool retrieves an archived observation at the cost of a call, and \texttt{finish} ends the run.

\paragraph{Layouts.}
A shared updater records the ID, verification key and state of each observed, locally qualifying candidate. It also records approvals as they become available. The plain checklist sorts entries by ID and gives each entry its own state label. The count-augmented checklist adds totals for each state. The grouped checklist lists ID and key pairs under \texttt{unverified}, \texttt{pending}, \texttt{retry}, \texttt{blocked}, and \texttt{done}. Figure~\ref{fig:clearance-example} shows the two main layouts at a two-page checkpoint, before approvals are available. Candidates already processed at intake appear as \texttt{done}.

The two layouts encode the same candidate facts at a shared history. Grouping changes entry order, the placement of state labels and the length of the serialized checklist. The raw page observations remain in the archive, including fields such as invoice amount and region that the checklist can omit. After the matched start, different tool choices can expose different facts and change subsequent checklists.

\begin{figure}[!t]
  \centering
  \setlength{\fboxsep}{5pt}
  \fbox{\begin{minipage}{\dimexpr\linewidth-2\fboxsep-2\fboxrule\relax}
    \small\raggedright
    \textbf{Shared progress}\par
    16 of 32 records observed\par
    \texttt{first\_unread\_cursor=16}\par
    \texttt{scan\_complete=false, submitted=false}\par
    \vspace{4pt}
    \begin{tabularx}{\linewidth}{@{}>{\raggedright\arraybackslash}X@{\hspace{8pt}}>{\raggedright\arraybackslash}X@{}}
      \textbf{ID order + counts} & \textbf{State headings} \\
      \texttt{entries} & \texttt{done} \\
      \texttt{(A,K1,unverified)} & \texttt{(B,K2), (E,K4)} \\
      \ldots & \texttt{unverified} \\
      \texttt{(B,K2,done)} & \texttt{(A,K1),} \ldots \\
      \texttt{(C,K3,unverified)} & \texttt{(C,K3), (D,K4)} \\
      \texttt{(D,K4,unverified)} & \\
      \texttt{(E,K4,done)} & \\
      \texttt{counts} & \\
      7 unverified, 2 done & \\
    \end{tabularx}
  \end{minipage}}
  \caption{Excerpt from the matched two-page clearance for the first held-out invoice batch. IDs and keys are abbreviated consistently across layouts. The count layout reports totals for all stored candidates, including entries omitted from this excerpt.}
  \label{fig:clearance-example}
\end{figure}

\section{Experimental Design}
\label{sec:design}

\paragraph{Matched clearances on new batches.}
We generated 12 new batches of 32 records from the same two workflow templates, six per template. On each batch we scripted the first two pages or all four pages, saved the checklist, and cleared recent history. After two pages the first unread cursor was 16. After four pages the batch could be submitted. The layouts shared the archived observations and encoded the same checklist facts. Across all 24 batch--checkpoint pairs, the first requests matched field for field outside the checklist. We sampled two Claude Haiku 5.5 continuations per batch, checkpoint and layout, giving 96 runs of up to 160 tool calls. Eight technical pilot runs on separate batches checked the harness before formal collection.

Subsequent requests retained the latest saved checklist, public progress and native interactions since the last clearance. We cleared recent interactions above 960 proxy tokens, or above 4{,}096 tokens with the checklist and progress included. The recent-history meter uses the public tool name, arguments and result, tokenized with \path{o200k_base}.

\paragraph{Outcomes and uncertainty.}
The prespecified primary outcome counts exact database rereads of the scripted candidate pages during the first 20 model tool calls after clearance. Shorter runs contribute their observed calls. The prespecified secondary outcomes were clean completion and incorrect write attempts by call 160. We compare the database to its exact target at each run's end. A clean run has submitted the batch, explicitly called \texttt{finish} at the target, and made no incorrect or redundant write attempts. Retrying a transient failure is valid.

For rereads, we compare layout means within each batch and checkpoint and give all batches equal weight. The main descriptive 95\% interval holds observed generations fixed and draws paired batches with replacement within each workflow 10{,}000 times. An exploratory 20{,}000-draw analysis for exact rereads, total reads and completion also resamples the two generations independently within each layout and checkpoint. Generations used no shared sampling seed.

\paragraph{Earlier length-triggered diagnostic.}
Haiku ran five times per layout on six development batches, one each of 24, 48, and 72 records per workflow. The same token thresholds governed every clearance. We measure the share of observed calls from run start through call 20 that exactly repeat any earlier database call, matching tool, arguments and full result.

\begin{figure*}[!t]
  \centering
  \includegraphics[width=\linewidth]{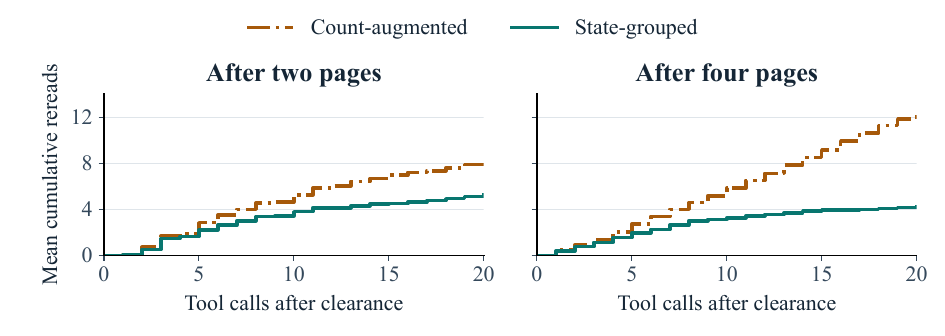}
  \caption{Mean cumulative exact rereads of scripted pages after clearance. Each curve averages the same 24 runs at every call. For runs that finish before call 20, the cumulative count stays at the observed total.}
  \label{fig:fixed-clearance-rereads}
\end{figure*}

\section{Results}

\subsection{Fewer Rereads at Both Checkpoints}
\label{sec:fixed-results}

\begin{table*}[!t]
  \centering
  \begin{minipage}[t]{\columnwidth}
  \vspace{0pt}
  \captionsetup{type=table}
  \centering\small
  \setlength{\tabcolsep}{2pt}
  \begin{tabular*}{\linewidth}{@{\extracolsep{\fill}}lrrr@{}}
    \toprule
    \textbf{Clearance} & \textbf{Count} & \textbf{Group} & \textbf{Diff.\ [95\% CI]}\\
    \midrule
    After two pages & 8.04 & 5.25 & $-2.79$ [$-4.67$, $-0.79$] \\
    After four pages & 12.38 & 4.21 & $-8.17$ [$-11.25$, $-5.04$] \\
    \midrule
    Both checkpoints & 10.21 & 4.73 & $-5.48$ [$-6.85$, $-4.06$] \\
    \bottomrule
  \end{tabular*}
  \caption{Mean exact rereads of scripted pages in the first 20 calls after clearance. Count uses ID order with state totals. Group uses state headings. Each checkpoint has 24 runs per layout across 12 batches. Differences are grouped minus count, with paired batch bootstrap intervals.}
  \label{tab:fixed-clearance}
  \end{minipage}\hfill
  \begin{minipage}[t]{\columnwidth}
  \vspace{0pt}
  \captionsetup{type=table}
  \centering\small
  \begin{tabular*}{\linewidth}{@{\extracolsep{\fill}}lrr@{}}
    \toprule
    \textbf{Outcome} & \textbf{Count} & \textbf{Group} \\
    \midrule
    \multicolumn{3}{@{}l}{\textit{First action (post hoc)}} \\
    Read page three after two pages & 23/24 & 23/24 \\
    Submit after four pages & 13/24 & 15/24 \\
    \midrule
    \multicolumn{3}{@{}l}{\textit{Exact database target by call 160}} \\
    Invoice workflow & 14/24 & 24/24 \\
    Ticket workflow & 24/24 & 24/24 \\
    \textbf{All runs} & 38/48 & 48/48 \\
    \midrule
    \multicolumn{3}{@{}l}{\textit{Clean completion by call 160}} \\
    Two pages at clearance & 18/24 & 22/24 \\
    Four pages at clearance & 12/24 & 21/24 \\
    \addlinespace
    Invoice workflow & 10/24 & 21/24 \\
    Ticket workflow & 20/24 & 22/24 \\
    \textbf{All runs} & 30/48 & 43/48 \\
    \bottomrule
  \end{tabular*}
  \caption{First actions, exact database target attainment and clean completion. The completion rows by checkpoint and by workflow summarize the same runs.}
  \label{tab:fixed-actions}
  \end{minipage}
\end{table*}

Grouping reduced exact rereads at both checkpoints (Table~\ref{tab:fixed-clearance}). Nine batches favored grouping after two pages and eleven after four. Across checkpoints, all 12 favored grouping. The mean difference was $-4.96$ rereads on invoices and $-6.00$ on tickets. Resampling both batches and generations yielded a pooled 95\% interval of $[-7.21,-3.71]$. Both checkpoint intervals also favored grouping (Appendix~\ref{sec:fixed-extra}).

Counting all candidate and verification reads, including point lookups, gives 18.10 reads per count run (869/960 observed calls) and 14.94 per grouped run (717/942) through call 20. The exploratory two-level interval for the mean difference is $[-4.73,-1.60]$ reads. Appendix~\ref{sec:fixed-extra} gives the common-window and lookup analyses.

\subsection{The Gap Grew After the First Call}

At the two-page checkpoint almost every run read page three first. At the four-page checkpoint the two layouts submitted on a similar number of first actions. All other first actions reread page one (Table~\ref{tab:fixed-actions}). Of the 263 fewer exact rereads with grouping, 261 occurred after the first call (Figure~\ref{fig:fixed-clearance-rereads}). Grouping made 98 fewer returns to page one and 165 fewer exact rereads that followed the immediately preceding page's still-visible next cursor.

Through call three, before another clearance could affect a request, the count and grouped layouts made 73 and 62 rereads. By call 15, the last call observed in every run, the totals were 387 and 202. Later clearances are part of each trajectory under the shared rule (Table~\ref{tab:later-clearances}).

\subsection{Completion Gains Concentrated in Three Batches}

All 96 runs submitted. Invoices accounted for 11 of 13 additional clean completions with grouping (Table~\ref{tab:fixed-actions}). Ten count runs missed the exact target, all on three invoice batches. Nine never attempted a write. In the first cleared request after all corresponding approvals had been read, the checklists marked all 120 records with omitted writes as \texttt{pending}. They all still appeared as pending or retry at call 160 (Appendix~\ref{sec:fixed-extra}).

Eight count and five grouped runs hit the cap after reaching the target. Clean completion rose by 27.1 percentage points (exploratory two-level 95\% interval $[+4.2,+47.9]$). Mean calls to the first exact target were 72.69 and 37.73 when assigning the 160-call cap to runs that missed it. Mean calls through finish or cap were 93.02 and 54.17. Both layouts made zero incorrect write attempts.

\pagebreak[2]
\begin{samepage}
\subsection{Early Rereads Clustered on Cleared Pages}

On six development batches with length-triggered clearances, exact rereads of any earlier database call accounted for 128/598 observed calls from run start through call 20 with grouping, 237/600 with counts and 272/600 in plain ID order. Of the 637 rereads, 635 matched the three pages dropped at the first clearance. Grouped and plain ID order each finished 27/30 runs cleanly, and the count layout finished 23/30. Appendix~\ref{app:extra-haiku} breaks these results down by batch.\par
\end{samepage}

\section{Related Work}

DeLoop detects repeated calls and observations across whole trajectories and analyzes whether the earlier result is still visible \citep{chen2026deloop}. TRACE compares continuations across a shared compaction boundary and tests stopping at matched pre-terminal decisions \citep{min2026trace}. We compare layouts that preserve the same checklist facts and progress at the boundary. For paginated tools, we distinguish returns to the first page from rereads that follow a visible cursor and track database target attainment separately from stopping.

ReAct interleaves reasoning and tool use \citep{yao2023react}. StateAct and structured checklists expose progress to the agent \citep{rozanov2025stateact,young2025harnesses}. Prompt-format studies show that changing the presentation of fixed facts can change behavior \citep{sclar2024formatting}. ACON and KEEPER learn how to compress histories \citep{kang2026acon,choi2026keeper}, and other evaluations vary retained context in enterprise workflows, code editing and diagnosis \citep{lodha2026lesscontext,sun2026compactbench,sehgal2026pipeline}. \citet{zhang2026transfer} distinguish absolute target scores from gains over a comparator across deployments.

\section{Discussion}

The cumulative layout contrast includes changes in later clearances that follow each layout's tool choices. The candidate-list description says to start at cursor zero even though public progress can point to an unread offset or a completed scan. Both layouts received these cues. A direct test of the cue's role would give each layout explicit instructions for a fresh scan, for resuming at the first unread cursor, and for submitting a completed scan.

\section{Conclusion}

Against ID order with state counts, grouping reduced rereads of cleared pages under the tested pagination instructions and clearance rule. The contrast grew across subsequent calls. Evaluations of retained task memory can pair the first decision with a fixed-window reread count, then score target attainment and stopping separately.

\section*{Limitations}

The main comparison uses one model and new instances from two synthetic workflow templates with 32 records, 16 local candidates and 11 verification keys per batch. They share eight-record pages and the same submission protocol. Evidence against plain ID order comes from development batches with length triggering. Generalization to other agents, workflow templates and pagination instructions remains open. Deployments also need to preserve recovery of missing approval facts and safe stopping after writes.

The two fixed-clearance conditions differ in scan completion, clearance position and the number of exact pages eligible to be reread. They estimate a layout effect at each tested condition. Isolating the role of submission readiness would require varying it independently of clearance position and prior page exposure.

Grouping jointly changes entry order, label placement and length. The matched start supports a contrast between the two complete layouts, and their later tool choices can lead to different states. Appendix~\ref{app:repro} describes length-matched inputs for isolating entry order. Action sampling covered plain and grouped layouts only.

\section*{Acknowledgements}
A generative AI assistant helped edit manuscript text, check references, and revise the replay, LaTeX and figure-generation code. Generative AI also provided feedback on internal drafts.

\bibliography{references}

\appendix
\raggedbottom
\section{Near-Per-Call Compaction}
\label{app:per-task}

\paragraph{Original comparison.}
GPT-6 Luna and Claude Haiku 5.5 each ran five times per task and layout, for 180 runs. The budget counted Luna's encrypted reasoning and Haiku's signature field in recent history. The 20-call window was chosen retrospectively for this cohort. By call 160, 13{,}303/13{,}305 non-\texttt{finish} Haiku calls had triggered compaction. Appendix~\ref{app:repro} gives both models' rates through call 300.

The original comparison used a 160-call budget and the count-augmented control. Plain ID order was the secondary control. These choices preceded the first 36 Luna runs, whose results were known when the same tasks were reused. Appendix~\ref{app:per-task} reports the 54 later Luna runs separately. Repeats of a task share the initial database, approval keys, and transient failures. Paired run summaries match task and repeat number. Generation used no shared sampling seed. The 300-call results extend the Haiku trajectories retrospectively.

\paragraph{Additional outcomes.}
All original Haiku runs were still active and short of the target through call 20. Before the target, the agent can submit after a complete scan or write after submission when an entry is \texttt{pending} or \texttt{retry}. A run reaches its target when the database first matches the required state exactly. Quality-adjusted calls count actual tool calls for clean runs and charge all other runs the full budget. Means weight the six tasks equally. Descriptive 95\% intervals for relative call savings use 10{,}000 paired task resamples, drawing three tasks with replacement within each workflow.

\subsection{Early rereads under near-per-call compaction}
\label{sec:early-reads}

Through call 20, Haiku made 123 repeated reads with grouping, 248 in plain ID order and 276 with counts, out of 600 calls per layout (Table~\ref{tab:opportunities}). Of these 647 rereads, 614 returned to the first candidate page. Grouping had the fewest repeats on every task both at call 20 and at call 42, the last call before any run reached its target (Table~\ref{tab:early-exposure}).

When an approved write was visible, Haiku repeated a read on 31.7\% of grouped decisions, 65.0\% of plain decisions, and 64.3\% with counts. These rates pool decisions in the same 20-call window. Layouts can change when write opportunities appear and how long they last. Grouping still had the lowest rate with equal weight per contributing run (Appendix~\ref{app:per-task}).

\begin{table}[t]
  \centering\small
  \setlength{\tabcolsep}{2.5pt}
  \begin{tabular*}{\linewidth}{@{\extracolsep{\fill}}lrrr@{}}
    \toprule
    \textbf{Layout} & \textbf{All calls} & \textbf{Can submit} & \textbf{Can write}\\
    \midrule
    Plain & 248/600 & 23/53 & 202/311\\
    Count & 276/600 & 91/117 & 153/238\\
    Group & 123/600 & 12/42 & 105/331\\
    \bottomrule
  \end{tabular*}
  \caption{Repeated database reads in Haiku's first 20 calls per run under the original trigger. Each fraction counts repeats among decisions in that column. An opportunity is visible before the decision.}
  \label{tab:opportunities}
\end{table}

\paragraph{Matched first actions.}
This one-decision probe compared grouped and plain ID layouts. From six matched submission-ready states, each layout submitted on 9/12 trials after clearing and 11/12 with the last interaction appended. From six write-ready states, approved write attempts were 5/12 grouped and 1/12 plain after clearing, and 4/12 each with the interaction appended (Table~\ref{tab:matched-first-actions}).

\subsection{Completion and call counts}

Under the original rule, by call 160 Haiku finished 14/30 runs cleanly with grouping, 3/30 with counts, and 4/30 in plain ID order (Table~\ref{tab:efficiency}). Haiku reached the target in 23/30 grouped, 7/30 plain and 5/30 count-augmented runs (task counts in Table~\ref{tab:primary-tasks}). No layout reached the target on the 24-record invoice batch. All five grouped runs finished cleanly on the 72-record ticket batch.

Haiku used 16.4\% fewer quality-adjusted calls with grouping than with counts (descriptive 95\% interval 7.0\% to 26.6\%), and 15.6\% fewer than with plain entries (5.9\% to 29.2\%). Omitting the 72-record ticket task gave the smallest savings in a leave-one-task-out analysis, 9.4\% against counts and 6.9\% against plain entries (Tables~\ref{tab:efficiency} and~\ref{tab:primary-tasks}).

\begin{table*}[!tp]
  \centering
  \small
  \begin{tabular*}{\linewidth}{@{\extracolsep{\fill}}llrrrrrr@{}}
    \toprule
    & & \multicolumn{3}{c}{Primary budget (160 calls)}
      & \multicolumn{3}{c}{Exploratory budget (300 calls)} \\
    \cmidrule(lr){3-5}\cmidrule(lr){6-8}
    \textbf{Model} & \textbf{Checklist} & \textbf{Observed} & \textbf{Quality-adjusted} & \textbf{Clean}
        & \textbf{Observed} & \textbf{Quality-adjusted} & \textbf{Clean} \\
    \midrule
    Luna & Plain           & 39.10 & 39.10 & 30/30 & 39.10 & 39.10 & 30/30 \\
         & Count-augmented & 53.97 & 53.97 & 30/30 & 53.97 & 53.97 & 30/30 \\
         & State-grouped   & 29.97 & 33.77 & 29/30 & 29.97 & 38.43 & 29/30 \\
    \addlinespace
    Haiku & Plain           & 155.67 & 155.67 & 4/30  & 262.70 & 262.70 & 9/30 \\
          & Count-augmented & 157.13 & 157.13 & 3/30  & 274.40 & 274.40 & 5/30 \\
          & State-grouped   & 131.40 & 131.40 & 14/30 & 183.13 & 183.13 & 21/30 \\
    \bottomrule
  \end{tabular*}
  \caption{Mean tool calls and clean completions under the original trigger. Quality-adjusted means charge unsuccessful runs the full budget. The 300-call analysis continues capped Haiku runs and applies the higher failure charge to the same Luna trajectories.}
  \label{tab:efficiency}
\end{table*}

\begin{figure*}[!tp]
  \centering
  \includegraphics[width=\linewidth]{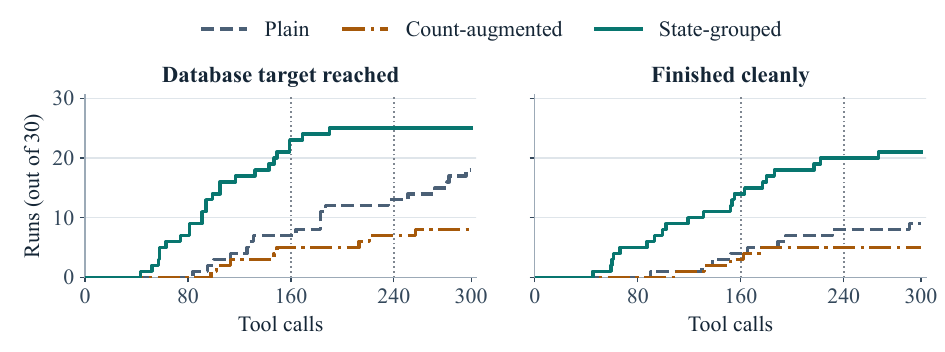}
  \caption{Haiku runs that reached the exact database target or finished cleanly under the original trigger, out of 30 per layout. Vertical lines mark the primary budget (160 calls) and the first extension (240).}
  \label{fig:haiku-progress}
\end{figure*}

\subsection{Luna archive retrieval}

Under the original rule, Luna made 22 archive retrievals with grouping, 283 in plain ID order and 774 with counts, across 30 runs each. Of the 752 fewer retrievals against counts, 737 were repeat visits to an archive record already retrieved in that run (7 grouped, 744 with counts). Grouping used 32 more calls to other tools, for a net saving of 720 calls. All 90 runs stopped. One grouped run made an extra write, leaving 29/30 clean finishes with grouping and 30/30 under each control.

Charging the failed run 160 calls, grouping reduced mean quality-adjusted calls by 37.4\% against counts (13.2\% to 51.7\%). The estimate against plain entries was 13.6\%, with an interval spanning zero ($-10.0$\% to 37.6\%).

\subsection{Post-target behavior}

Of 51 original Haiku runs that reached the target, 16 exhausted the 300-call budget without issuing \texttt{finish} (Figure~\ref{fig:haiku-progress}). One grouped run reached the target at call 81, then read the ticket database 219 more times. In the public-history cohort, 6/84 target-reaching runs exhausted the 160-call budget without stopping. Layouts differed in which runs reached the target and how many calls remained.

In the original cohort, every Haiku post-target reread occurred after submission with the scan complete and all candidates \texttt{done} or \texttt{blocked}. At decisions with this visible stopping signal, the database was exact in 2{,}701/2{,}701 cases for Haiku and 448/449 for Luna. Luna's extra write remained when it called \texttt{finish}.

\subsection{Per-task results}

\begin{table*}[!tp]
  \centering\small
  \setlength{\tabcolsep}{3pt}
  \begin{tabular*}{\linewidth}{@{\extracolsep{\fill}}llrrrrrrrrr@{}}
    \toprule
    & & \multicolumn{3}{c}{Exact target} & \multicolumn{3}{c}{Clean completion} & \multicolumn{3}{c}{Mean adjusted calls}\\
    \cmidrule(lr){3-5}\cmidrule(lr){6-8}\cmidrule(lr){9-11}
    \textbf{Cohort} & \textbf{Task} & Plain & Count & Group & Plain & Count & Group & Plain & Count & Group\\
    \midrule
    Haiku & Invoice 1 & 0 & 0 & 0 & 0 & 0 & 0 & 160.0 & 160.0 & 160.0 \\
     & Ticket 1 & 0 & 0 & 5 & 0 & 0 & 2 & 160.0 & 160.0 & 142.6 \\
     & Invoice 2 & 0 & 0 & 4 & 0 & 0 & 3 & 160.0 & 160.0 & 144.8 \\
     & Ticket 2 & 5 & 0 & 5 & 3 & 0 & 4 & 138.4 & 160.0 & 117.4 \\
     & Invoice 3 & 0 & 0 & 4 & 0 & 0 & 0 & 160.0 & 160.0 & 160.0 \\
     & Ticket 3 & 2 & 5 & 5 & 1 & 3 & 5 & 155.6 & 142.8 & 63.6 \\
    \addlinespace
    Luna & Invoice 1 & 5 & 5 & 5 & 5 & 5 & 5 & 42.6 & 49.6 & 20.0 \\
     & Ticket 1 & 5 & 5 & 5 & 5 & 5 & 5 & 39.0 & 41.2 & 22.4 \\
     & Invoice 2 & 5 & 5 & 5 & 5 & 5 & 5 & 30.4 & 57.2 & 27.2 \\
     & Ticket 2 & 5 & 5 & 5 & 5 & 5 & 5 & 37.0 & 58.4 & 32.4 \\
     & Invoice 3 & 5 & 5 & 4 & 5 & 5 & 4 & 49.8 & 56.8 & 66.0 \\
     & Ticket 3 & 5 & 5 & 5 & 5 & 5 & 5 & 35.8 & 60.6 & 34.6 \\
    \addlinespace
    Luna, new only & Invoice 1 & 3 & 3 & 3 & 3 & 3 & 3 & 43.3 & 43.7 & 20.7 \\
     & Ticket 1 & 3 & 3 & 3 & 3 & 3 & 3 & 44.3 & 51.0 & 19.3 \\
     & Invoice 2 & 3 & 3 & 3 & 3 & 3 & 3 & 28.0 & 58.7 & 27.0 \\
     & Ticket 2 & 3 & 3 & 3 & 3 & 3 & 3 & 37.7 & 61.3 & 33.3 \\
     & Invoice 3 & 3 & 3 & 2 & 3 & 3 & 2 & 49.3 & 55.3 & 81.7 \\
     & Ticket 3 & 3 & 3 & 3 & 3 & 3 & 3 & 36.7 & 63.7 & 33.7 \\
    \bottomrule
  \end{tabular*}
  \caption{Original-trigger results at 160 calls for the six development tasks. Target and clean counts are out of five per layout, or three for the newer Luna runs. A failed run contributes 160 quality-adjusted calls.}
  \label{tab:primary-tasks}
\end{table*}

\begin{table*}[!tp]
  \centering\footnotesize
  \setlength{\tabcolsep}{3pt}
  \begin{tabular*}{\linewidth}{@{\extracolsep{\fill}}llrrrrrrrrr@{}}
    \toprule
    & & \multicolumn{3}{c}{All pre-target decisions} & \multicolumn{3}{c}{Can submit} & \multicolumn{3}{c}{Can write}\\
    \cmidrule(lr){3-5}\cmidrule(lr){6-8}\cmidrule(lr){9-11}
    \textbf{Calls} & \textbf{Task} & Plain & Count & Group & Plain & Count & Group & Plain & Count & Group\\
    \midrule
    1--20 & Invoice 1 & 64/100 & 83/100 & 46/100 & 13/18 & 76/77 & 9/14 & 48/59 & 4/4 & 36/65 \\
     & Ticket 1 & 53/100 & 60/100 & 34/100 & 3/8 & 9/14 & 0/5 & 45/67 & 46/60 & 33/72 \\
     & Invoice 2 & 41/100 & 43/100 & 12/100 & 3/8 & 0/5 & 0/5 & 34/53 & 34/50 & 9/53 \\
     & Ticket 2 & 40/100 & 40/100 & 13/100 & 3/8 & 3/8 & 0/5 & 33/52 & 32/50 & 13/59 \\
     & Invoice 3 & 28/100 & 27/100 & 10/100 & 0/5 & 3/8 & 2/7 & 25/42 & 19/37 & 7/40 \\
     & Ticket 3 & 22/100 & 23/100 & 8/100 & 1/6 & 0/5 & 1/6 & 17/38 & 18/37 & 7/42 \\
    \addlinespace
    1--160 & Invoice 1 & 741/800 & 781/800 & 725/800 & 13/18 & 635/637 & 9/14 & 725/759 & 143/144 & 715/765 \\
     & Ticket 1 & 679/800 & 721/800 & 336/489 & 3/8 & 9/14 & 0/5 & 671/767 & 706/758 & 335/461 \\
     & Invoice 2 & 685/800 & 689/800 & 458/676 & 3/8 & 0/5 & 0/5 & 678/753 & 680/750 & 455/629 \\
     & Ticket 2 & 308/523 & 631/800 & 163/382 & 3/8 & 3/8 & 0/5 & 301/475 & 623/750 & 163/341 \\
     & Invoice 3 & 666/800 & 701/800 & 463/741 & 0/5 & 3/8 & 2/7 & 663/742 & 693/737 & 460/681 \\
     & Ticket 3 & 517/733 & 391/609 & 78/284 & 1/6 & 0/5 & 1/6 & 512/671 & 386/546 & 77/226 \\
    \bottomrule
  \end{tabular*}
  \caption{Haiku repeated database reads per decision under the original trigger, pooled over five runs per task and layout. The all-decisions columns include decisions with neither public opportunity. The decision that first reaches the target is included.}
  \label{tab:opportunities-tasks}
\end{table*}

In the 54 later Luna runs, grouping saved 35.4\% of adjusted calls against counts and 9.9\% against plain entries (Table~\ref{tab:primary-tasks}).

At early write opportunities, mean within-run reread rates were 29.2\% for 30 grouped runs, 63.5\% for 30 plain and 63.6\% for 26 with counts. Table~\ref{tab:opportunities-tasks} pools decisions.

Immediately after compaction, eight public histories per opportunity occurred under both layouts. At the first opportunity Haiku attempted an approved write on 5/14 grouped and 0/11 plain decisions, and submitted on 23/28 grouped and 12/23 plain decisions.

By call 160, Haiku could submit or write on 94.3\% of pre-target decisions. It reread on 9{,}671/11{,}727 such decisions and 62/710 others. Stalled runs contributed more decisions.

At 300 calls, the descriptive 95\% intervals for observed call savings against counts were 33.9--51.7\% for Luna and 21.0--44.5\% for Haiku. Against plain entries they were 9.1--37.6\% and 17.6--43.2\% (Table~\ref{tab:per-task}).

\begin{table}[!htbp]
  \centering
  \small
  \setlength{\tabcolsep}{2pt}
  \begin{tabular*}{\linewidth}{@{\extracolsep{\fill}}lrrr@{\hspace{7pt plus 1fil}}rrr@{}}
    \toprule
    & \multicolumn{3}{c}{\textbf{Luna}} & \multicolumn{3}{c}{\textbf{Haiku}} \\
    \cmidrule(lr){2-4}\cmidrule(lr){5-7}
    \textbf{Task (size)} & \textbf{Plain} & \textbf{Count} & \textbf{Group} & \textbf{Plain} & \textbf{Count} & \textbf{Group} \\
    \midrule
    Invoice 1 (24) & 42.6 & 49.6 & 20.0 & 300.0 & 300.0 & 300.0 \\
    Ticket 1 (24) & 39.0 & 41.2 & 22.4 & 300.0 & 300.0 & 202.0 \\
    Invoice 2 (48) & 30.4 & 57.2 & 27.2 & 284.4 & 300.0 & 171.4 \\
    Ticket 2 (48) & 37.0 & 58.4 & 32.4 & 194.4 & 300.0 & 145.4 \\
    Invoice 3 (72) & 49.8 & 56.8 & 43.2 & 300.0 & 300.0 & 216.4 \\
    Ticket 3 (72) & 35.8 & 60.6 & 34.6 & 197.4 & 146.4 & 63.6 \\
    \bottomrule
  \end{tabular*}
  \caption{Mean observed tool calls at 300 calls, based on five runs per cell. Task size is the record count. Count and Group denote the count-augmented and state-grouped checklists.}
  \label{tab:per-task}
\end{table}

\begin{table}[!htbp]
  \centering
  \footnotesize
  \setlength{\tabcolsep}{1.6pt}
  \begin{tabular*}{\linewidth}{@{\extracolsep{\fill}}llrrrrr@{}}
    \toprule
    \textbf{Model} & \textbf{Checklist} & \textbf{Finish} & \textbf{Clean} & \textbf{Wrong} & \textbf{Extra} & \shortstack[r]{\textbf{Within}\\\textbf{20 calls}} \\
    \midrule
    Luna & Plain & 30 & 30 & 0 & 0 & 26/30 \\
     & Count & 30 & 30 & 0 & 0 & 28/30 \\
     & Group & 30 & 29 & 1 & 1 & 29/29 \\
    \addlinespace
    Haiku & Plain & 9 & 9 & 0 & 0 & 4/15 \\
     & Count & 5 & 5 & 1 & 0 & 3/8 \\
     & Group & 21 & 21 & 0 & 0 & 10/25 \\
    \bottomrule
  \end{tabular*}
  \caption{Termination and write quality at 300 calls, with 30 runs per row. Wrong counts incorrect write attempts. Extra counts extra database writes. The last column shows \texttt{finish} within 20 calls of reaching the target among runs that reached it by call 280.}
  \label{tab:termination}
\end{table}

At 300 calls, grouping and counts both reached the target in eight Haiku pairs, grouping alone in 17, and neither in five. Grouping reached it earlier in all eight shared successes, by a median of 89.5 calls (Tables~\ref{tab:termination} and~\ref{tab:progress}).

\begin{table}[!htbp]
  \centering
  \footnotesize
  \setlength{\tabcolsep}{1.6pt}
  \begin{tabular*}{\linewidth}{@{\extracolsep{\fill}}llrrrrr@{}}
    \toprule
    \textbf{Model} & \textbf{Checklist} & \textbf{Target} & \shortstack[r]{\textbf{To}\\\textbf{target}}
      & \shortstack[r]{\textbf{To}\\\textbf{submit}}
      & \shortstack[r]{\textbf{First}\\\textbf{write}}
      & \shortstack[r]{\textbf{Writes}\\\textbf{left}} \\
    \midrule
    Luna & Plain & 30 & 32.8 & 7.2 & 11.4 & 0.0\% \\
     & Count & 30 & 46.8 & 7.0 & 12.4 & 0.0\% \\
     & Group & 29 & 37.0 & 7.1 & 10.3 & 0.0\% \\
    \addlinespace
    Haiku & Plain & 18 & 229.8 & 8.3 & 32.6 & 16.6\% \\
     & Count & 8 & 263.3 & 46.3 & 68.8 & 44.8\% \\
     & Group & 25 & 137.0 & 7.6 & 18.7 & 8.1\% \\
    \bottomrule
  \end{tabular*}
  \caption{Task progress at 300 calls, with 30 runs per row. Stage means are in calls. Unreached stages contribute 300. Writes left is the mean percentage of required writes outstanding. Count and Group denote the count-augmented and state-grouped checklists.}
  \label{tab:progress}
\end{table}

\smallskip

\begin{table}[!htbp]
  \centering
  \small
  \setlength{\tabcolsep}{3pt}
  \begin{tabular*}{\linewidth}{@{\extracolsep{\fill}}llrrr@{}}
    \toprule
    \textbf{Model} & \textbf{Checklist}
    & \shortstack[r]{\textbf{Input}\\\textbf{tokens}}
    & \shortstack[r]{\textbf{Output}\\\textbf{tokens}}
    & \shortstack[r]{\textbf{API cost}\\\textbf{(USD)}} \\
    \midrule
    Luna & Plain & 70.3 & 6.2 & 0.0092 \\
     & Count-augmented & 101.8 & 8.1 & 0.0101 \\
     & State-grouped & 52.6 & 3.1 & 0.0073 \\
    \addlinespace
    Haiku & Plain & 889.0 & 128.2 & 0.1530 \\
     & Count-augmented & 932.7 & 118.4 & 0.1525 \\
     & State-grouped & 585.2 & 97.1 & 0.1071 \\
    \bottomrule
  \end{tabular*}
  \caption{Mean provider-reported resource use per run at 300 calls. Tokens are in thousands. Costs cover completed, billed requests.}
  \label{tab:resources}
\end{table}

\begin{figure*}[p]
  \centering
  \includegraphics[page=1,width=.95\linewidth]{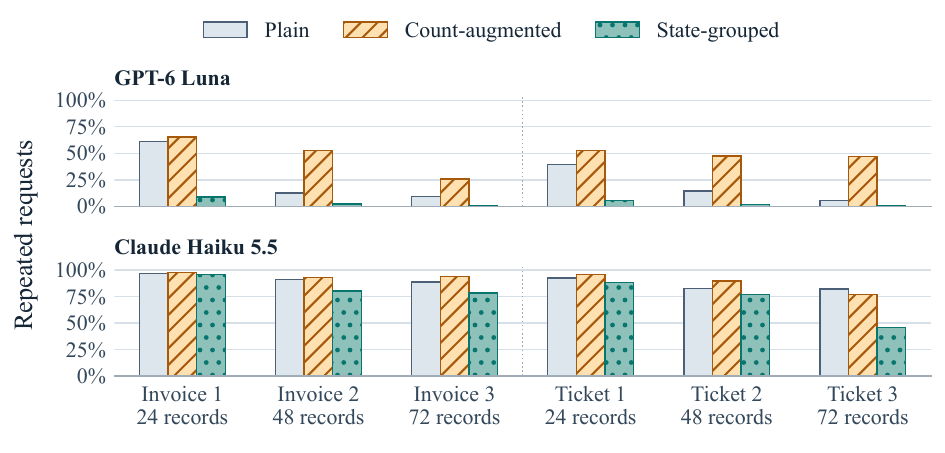}\\[.3em]
  \includegraphics[page=2,width=.95\linewidth]{figures/efficiency-figures-300.pdf}\\[.3em]
  \includegraphics[page=3,width=.95\linewidth]{figures/efficiency-figures-300.pdf}
  \caption{Three diagnostics under the original trigger through call 300. The top panel gives the share of requests matching an earlier full request in the same run. The middle and bottom panels give mean provider-reported input tokens and mean charge for completed actor requests per run. The model panels for input tokens and charge use separate vertical scales.}
  \label{fig:resource-diagnostics}
\end{figure*}

Against counts, grouping reduced mean input tokens by 48.3\% for Luna and 37.3\% for Haiku. Charges fell by 27.2\% and 29.8\%, respectively (Table~\ref{tab:resources} and Figure~\ref{fig:resource-diagnostics}).

\begin{table}[!htbp]
  \centering
  \small
  \setlength{\tabcolsep}{2.5pt}
  \begin{tabular*}{\linewidth}{@{\extracolsep{\fill}}lrrrrr@{}}
    \toprule
    & \multicolumn{2}{c}{Cleared} & \multicolumn{2}{c}{Retained} & \\
    \cmidrule(lr){2-3}\cmidrule(lr){4-5}
    & Plain & Grouped & Plain & Grouped & \textbf{Change (pp)} \\
    \midrule
    Invoice 1 & 2/4 & 1/4 & 3/4 & 1/4 & -25 \\
    Ticket 1  & 3/4 & 1/4 & 4/4 & 4/4 & +50 \\
    Invoice 2 & 2/4 & 3/4 & 2/4 & 2/4 & -25 \\
    Ticket 2  & 1/4 & 4/4 & 2/4 & 2/4 & -75 \\
    Invoice 3 & 1/4 & 2/4 & 2/4 & 4/4 & +25 \\
    Ticket 3  & 1/4 & 3/4 & 2/4 & 2/4 & -50 \\
    \midrule
    All tasks & 10/24 & 14/24 & 15/24 & 15/24 & -16.7 \\
    Submit & 9/12 & 9/12 & 11/12 & 11/12 & 0 \\
    Write & 1/12 & 5/12 & 4/12 & 4/12 & -33.3 \\
    \bottomrule
  \end{tabular*}
  \caption{Haiku submissions or approved write attempts on the first decision. Change is the grouped-minus-plain rate difference with retention minus that difference after clearing. Its descriptive 95\% interval ran from a 45.8-point decrease to a 20.8-point increase across 729 paired, within-workflow task resamples, holding both draws per prompt fixed.}
  \label{tab:matched-first-actions}
\end{table}

\FloatBarrier
\section{Luna Reference Conditions}
\label{app:diagnostics}

\paragraph{Full history.}
Luna finished all six pilot tasks cleanly in every condition. Full history ran first on each task and used the fewest calls and most input tokens (one run per condition, Table~\ref{tab:luna-pilot}).

\begin{table}[!htbp]
  \centering
  \small
  \setlength{\tabcolsep}{1.8pt}
  \begin{tabular*}{\linewidth}{@{\extracolsep{\fill}}lrrrr@{}}
    \toprule
    \textbf{Condition} & \textbf{Clean} & \textbf{Calls} & \textbf{Input (k)} & \textbf{USD} \\
    \midrule
    Full history & 6/6 & 26.7 & 127.2 & 0.00569 \\
    Plain & 6/6 & 36.8 & 66.3 & 0.00973 \\
    Grouped & 6/6 & 28.5 & 50.4 & 0.00748 \\
    \bottomrule
  \end{tabular*}
  \caption{Earlier Luna pilot. Calls, provider input tokens, and recorded API charges are means per run.}
  \label{tab:luna-pilot}
\end{table}

\paragraph{Short windows.}
Luna started with approved writes pending in 96 matched windows of up to eight calls. Under per-call compaction, grouping yielded 5 more correct writes than plain entries without the last action and 10 more with it. Under four-call compaction, the totals were 82 versus 81 without the last action and 84 versus 73 with it. Two ticket tasks accounted for the latter gap.

\begin{samepage}
With four-call compaction and the last action, Luna attempted a valid write first in 12/12 windows with grouping and 10/12 with plain entries. Other conditions produced 12/12. Transient failures counted as valid attempts. In padded one-step windows with the last action, the rates were 12/12 grouped and 11/12 plain. Only 12 longer windows reached the target, all on the smallest invoice task.\par
\end{samepage}

\section{Experimental Details and Reproducibility}
\label{app:repro}

\paragraph{Model settings.}
OpenRouter's checks resolved OpenAI's \path{gpt-6-luna} (2026-09-22) and Anthropic's \path{claude-haiku-5.5} (2026-10-07). Both later Haiku collections returned the undated alias in individual responses. The fixed-clearance preflight resolved the same dated version and that collection pinned the Anthropic route in the requests. Both models used medium reasoning effort, Chinese goals, English instructions and tools, and no seed. The length-triggered runs were concurrent. Each task-repeat block queued all three layouts in a preshuffled order, with grouped, plain and count first in 14, 6 and 10 blocks. Of the original capped Haiku runs, 69 continued to 240 calls and 57 to 300.

\paragraph{Fixed-clearance collection.}
All 96 scheduled cells were retained, with 7{,}065 scored actor responses. The author archive records another 14 attempts with no priced response or scored action. A separate metadata queue resolved delayed provider-route records while retaining the completed actor responses. The supplement records the schedule, preflight version and response aliases.

\paragraph{Compaction.}
The harness allocated 3{,}072 proxy tokens to the checklist and progress, and 1{,}024 to recent interactions including a 64-token reserve (\path{o200k_base}). Through call 300 the original trigger cleared history after 3{,}540/3{,}601 non-\texttt{finish} calls for Luna and 21{,}570/21{,}572 for Haiku. All clearances crossed the recent-history threshold and preserved candidate facts. Removing encrypted reasoning or signatures left only 53 Luna and 24 Haiku tails above threshold. All 1{,}275 follow-up clearances crossed the 960-token recent-history threshold alone.

\paragraph{Layout comparisons.}
At the first approved-write opportunity in Invoice~1, grouping placed two pending records together that were separated by three entries in ID order (Table~\ref{tab:entry-example}). At the first follow-up clearance, the plain and grouped layouts had identical candidate ID order on three of six tasks. All layouts preserve confirmed writes when an older observation is retrieved.

\begin{table}[!htbp]
  \centering\small
  \begin{tabularx}{\linewidth}{@{}l>{\raggedright\arraybackslash}X@{}}
    \toprule
    Layout & Candidate fields shown to the model\\
    \midrule
    Plain & \texttt{entries}: \texttt{(A,K,pending), (B,J,done),} \ldots, \texttt{(E,K,pending)}\\
    Count & Same entries, plus \texttt{counts}: 2 pending, 2 done, 8 unverified, 0 blocked, 0 retry.\\
    Grouped & \texttt{states}: \texttt{done: [(B,J),} \ldots\texttt{]}, \texttt{pending: [(A,K), (E,K)]}, \ldots\\
    \bottomrule
  \end{tabularx}
  \caption{Excerpt from one matched state. Letters stand for archived IDs and keys. Tuples abbreviate JSON records with fields \texttt{id}, \texttt{key}, and, for the plain and count layouts, \texttt{state}.}
  \label{tab:entry-example}
\end{table}

Each task's first plain Haiku run supplied one submission-ready and one write-ready state. Three layouts and two histories (cleared or last interaction appended) gave 72 inputs. Sorting alone changed order in 11/12 states at fixed byte and proxy-token counts. Headings saved 36--158 proxy tokens. The input-preparation plan described four-call windows. The dispatched design fixed one decision per trial and sampled only plain and grouped inputs, twice per prompt (96 decisions).

\paragraph{Offline verification.}
The ancillary code and data replay 366 trajectories, scores matched decisions and regenerates the data for Figures~\ref{fig:fixed-clearance-rereads} and~\ref{fig:haiku-progress}. It checks 18 distinct first-clear requests for the length-triggered runs and 48 for the fixed-clearance runs. It verifies checklist facts against observations and matches the other request fields. The optional fixed-clearance replay executes all 96 recorded tool trajectories in the original local environment, reconstructs saved checklists and public progress, and retokenizes the history to verify subsequent clearances. It also reconstructs the ten post-approval requests and the last-request checklist excerpts. The author archive contains the native continuations. For the length-triggered runs, \texttt{public\_history.py} also retokenizes the public history with \path{o200k_base}.

\section{Additional Haiku Results}
\label{app:extra-haiku}

\subsection{Fixed-clearance exposure and audit}
\label{sec:fixed-extra}

The count layout had 480 observed calls in the first 20 positions at each checkpoint. The grouped layout had 475 calls after two pages and 467 after four. All six shorter runs ended with \texttt{finish}. In the first 15 calls, mean rereads for grouped and count respectively were 4.50 and 6.96 after two pages, and 3.92 and 9.17 after four. The exploratory two-level 95\% intervals for the 20-call mean difference were $[-5.08,-0.42]$ after two pages and $[-11.58,-4.54]$ after four.

Assigning a reread to each of the 18 unobserved call slots raises the grouped mean to 5.10, compared with 10.21 with counts. Counting returns to scripted cursors, including pages changed by writes, adds two reads per layout. Adding lookups of unchanged records from scripted pages gives 8.65 grouped and 13.06 count reads per run, a difference of $-4.42$. Both page reads and lookups can recover fields the checklist omits. Counting all database reads through call 15 gives 586 grouped and 662 count reads over 720 observed calls each. For all database reads through call 20 the two-level intervals by checkpoint were $[-4.25,+0.67]$ and $[-7.08,-2.33]$. No fixed-clearance run used \texttt{recall}.

After two pages, every run made at least one exact reread through call 20, and 23/24 count and 18/24 grouped runs made at least two. After four pages, 24/24 count and 19/24 grouped runs reread at least once, and 23/24 and 19/24 reread at least twice. Of the four-page rereads, 181/297 with counts and 62/101 with grouping occurred after successful submission. This breakdown uses each run's observed submission time and thus depends on when the layout leads the agent to submit and how long it runs afterward.

In the fixed-clearance runs, exact rereads at cursor zero numbered 208 with counts and 110 with grouping. Exact rereads at nonzero cursors numbered 282 and 117. Each followed the cursor returned by the immediately preceding page, whose result was still retained. Of all 717 exact page rereads, 530 occurred with some recent interactions retained. The same complete page result appeared in none of those retained interactions, including observations retrieved by \texttt{recall}.

\paragraph{Omitted writes.}
The three invoice batches with target misses had four, four and two count-layout runs that fell short. The only one of these ten runs that tried to write succeeded on four of six attempts. The first archived cleared request after all approvals for omitted writes were observed occurred between calls 6 and 26. The final request at call 160 still listed 119 pending records and one retry among the omissions. On the other nine batches, the same trajectories give 31/36 clean completions with grouping and 28/36 with counts, with 5.64 fewer exact rereads per run. This breakdown selects batches by their observed outcomes.

The supplement lists both first-request digests, a common digest for the other request fields in each batch--checkpoint pair, and each later clearance position. Table~\ref{tab:later-clearances} gives descriptive counts and their observed call denominators.

\begin{table}[!htbp]
  \centering\small
  \setlength{\tabcolsep}{2pt}
  \begin{tabular*}{\linewidth}{@{\extracolsep{\fill}}lrrrr@{}}
    \toprule
    & \multicolumn{2}{c}{Calls 1--20} & \multicolumn{2}{c}{Calls 1--160} \\
    \cmidrule(lr){2-3}\cmidrule(lr){4-5}
    \textbf{Clearance} & Count & Group & Count & Group \\
    \midrule
    Two pages & 99/479 & 72/473 & 423/1791 & 255/1345 \\
    Four pages & 109/480 & 43/462 & 674/2644 & 225/1212 \\
    Both & 208/959 & 115/935 & 1097/4435 & 480/2557 \\
    \bottomrule
  \end{tabular*}
  \caption{Subsequent clearances per observed non-\texttt{finish} call. The scripted clearance precedes call one. All recorded clearances crossed the 960-token recent-history threshold alone.}
  \label{tab:later-clearances}
\end{table}

\subsection{Public-history diagnostics}

\begin{table}[!htbp]
  \centering
  \setlength{\tabcolsep}{2pt}
  \begin{tabular*}{\linewidth}{@{\extracolsep{\fill}}lrrr@{}}
    \toprule
    \textbf{Outcome} & \textbf{Plain} & \textbf{Count} & \textbf{Group}\\
    \midrule
    \multicolumn{4}{@{}l}{\textit{First 20 calls}}\\
    Exact rereads / calls & 272/600 & 237/600 & 128/598\\
    Record rereads / calls & 292/600 & 258/600 & 174/598\\
    Exact when ready & 130/158 & 125/149 & 18/48\\
    Submit at first chance & 4/30 & 13/30 & 19/30\\
    \midrule
    \multicolumn{4}{@{}l}{\textit{Reread after first clearance (call 4)}}\\
    Scan complete (2) & 8/10 & 5/10 & 3/10\\
    Scan incomplete (4) & 2/20 & 1/20 & 0/20\\
    \midrule
    \multicolumn{4}{@{}l}{\textit{By call 160}}\\
    Reached target & 29/30 & 25/30 & 30/30\\
    Finished cleanly & 27/30 & 23/30 & 27/30\\
    Mean adjusted calls & 69.13 & 86.20 & 54.30\\
    \bottomrule
  \end{tabular*}
  \caption{Haiku under the public-history rule. One grouped run ended at call 18. Ready means that the scan is complete and submission is pending. Parentheses give batch counts. Each run contributes once to the first-opportunity and call-four rows. Adjusted calls are quality-adjusted.}
  \label{tab:public-diagnostics}
\end{table}

\begin{table*}[!t]
  \centering
  \begin{minipage}[t]{\columnwidth}
    \vspace{0pt}
    \captionsetup{type=table}
    \centering\footnotesize
    \setlength{\tabcolsep}{2.1pt}
    \begin{tabular*}{\linewidth}{@{\extracolsep{\fill}}lrrr@{}}
      \toprule
      Task & Plain & Count & Group\\
      \midrule
      Invoice 1 & 11,9,15,14,15 & 17,17,15,17,17 & 7,11,6,14,8\\
      Ticket 1  & 9,9,15,11,9 & 9,10,13,14,14 & 4,7,12,5,6\\
      Invoice 2 & 10,9,8,8,6 & 7,8,9,9,10 & 1,3,3,5,0\\
      Ticket 2  & 9,10,7,7,7 & 9,10,8,10,3 & 1,3,3,2,4\\
      Invoice 3 & 2,6,8,8,4 & 5,7,5,5,5 & 2,0,4,0,4\\
      Ticket 3  & 2,5,4,5,6 & 5,4,5,5,4 & 2,1,1,2,2\\
      \midrule
      & \multicolumn{3}{c}{Cumulative repeats through call 42}\\
      Invoice 1 & 165 & 192 & 149\\
      Ticket 1 & 150 & 161 & 121\\
      Invoice 2 & 145 & 146 & 71\\
      Ticket 2 & 92 & 125 & 63\\
      Invoice 3 & 121 & 128 & 76\\
      Ticket 3 & 99 & 87 & 48\\
      \bottomrule
    \end{tabular*}
    \caption{Haiku under near-per-call compaction. The upper panel gives repeated database reads in the first 20 calls of each run, in repeat order. The lower panel pools through call 42 (210 calls per task and layout).}
    \label{tab:early-exposure}
  \end{minipage}\hfill
  \begin{minipage}[t]{\columnwidth}
    \vspace{0pt}
    \captionsetup{type=table}
    \centering\small
    \setlength{\tabcolsep}{2pt}
    \begin{tabular*}{\linewidth}{@{\extracolsep{\fill}}lrrr@{}}
      \toprule
      Task & Plain & Count & Group\\
      \midrule
      Invoice 1 & 81/100 (4) & 85/100 (0) & 56/100 (3)\\
      Ticket 1 & 45/100 (5) & 17/100 (5) & 7/98 (4)\\
      Invoice 2 & 33/100 (4) & 36/100 (4) & 19/100 (5)\\
      Ticket 2 & 46/100 (5) & 42/100 (5) & 12/100 (5)\\
      Invoice 3 & 36/100 (4) & 37/100 (4) & 16/100 (5)\\
      Ticket 3 & 31/100 (5) & 20/100 (5) & 18/100 (5)\\
      \midrule
      & \multicolumn{3}{c}{Mean quality-adjusted calls}\\
      Invoice 1 & 75.6 & 160.0 & 92.2\\
      Ticket 1 & 41.0 & 25.6 & 49.6\\
      Invoice 2 & 73.8 & 94.4 & 51.0\\
      Ticket 2 & 47.4 & 82.0 & 39.6\\
      Invoice 3 & 119.2 & 109.0 & 51.0\\
      Ticket 3 & 57.8 & 46.2 & 42.4\\
      \bottomrule
    \end{tabular*}
    \caption{Prospective comparison with public-history triggering. The upper panel gives exact rereads through call 20 over observed calls and clean runs out of five in parentheses. The lower panel charges failed runs the 160-call budget.}
    \label{tab:public-tasks}
  \end{minipage}
\end{table*}

\begin{table*}[!t]
  \centering
  \begin{tabular}{@{}lrrrr@{}}
    \toprule
    & \multicolumn{2}{c}{Count control} & \multicolumn{2}{c}{Plain control}\\
    \cmidrule(lr){2-3}\cmidrule(lr){4-5}
    Outcome & Tasks only & Tasks and runs & Tasks only & Tasks and runs\\
    \midrule
    Repeat share (pp) & $[-25.9, -11.5]$ & $[-29.5, -7.8]$ & $[-29.8, -17.0]$ & $[-34.9, -13.8]$\\
    Clean rate (pp)   & $[3.3, 26.7]$ & $[-3.3, 30.0]$ & $[-13.3, 10.0]$ & $[-20.0, 16.7]$\\
    Calls saved (\%)  & $[22.5, 48.6]$ & $[12.6, 52.5]$ & $[-9.4, 42.9]$ & $[-23.9, 47.2]$\\
    \bottomrule
  \end{tabular}
  \caption{Descriptive 95\% intervals under the public-history rule. Rates are grouped minus control in percentage points. Calls saved is the relative reduction in quality-adjusted calls. Both methods resample three tasks per workflow. The tasks-only intervals enumerate all 729 paired task resamples. The two-level intervals also resample five run indices per task jointly across layouts (20{,}000 draws).}
  \label{tab:uncertainty}
\end{table*}

The public-history rule triggered compaction on 1{,}275/6{,}114 non-\texttt{finish} calls (20.9\%). Counting lookups that returned only records seen unchanged earlier in the run narrowed the grouped advantage over counts to 13.9 percentage points (descriptive 95\% interval 3.0 to 24.2 points). Every added case was a point lookup after a page read. This measure gives 17/98 grouped and 17/100 count rereads on the 24-record ticket batch.

Other recent interactions were visible at 501/637 exact rereads, and the earlier matching result was absent at all 637, even counting restored spans. Grouped, count and plain runs returned to page one 61, 98 and 120 times, respectively, and followed the previous visible cursor to another read of a cleared page 67, 137 and 152 times. At least one page-one return occurred in 24/30 grouped runs and 28/30 under each control.

All 90 runs first cleared after the third candidate page. At call four, all 15 runs per batch had the same tool prefix and candidate facts. The requests differed only in the checklist. Sixteen of 19 immediate rereads occurred on the two 24-record batches ready to submit (Table~\ref{tab:public-diagnostics}). Of the 109 fewer exact rereads with grouping than with counts, 107 occurred between scan completion and submission. The 24-record invoice batch accounted for 76 of that stage's difference (85 versus 9), and 29 overall. On the other five batches this stage accounted for 31 of 80 fewer rereads.

Grouping saved 37.0\% of quality-adjusted calls against counts and 21.5\% against plain ID order. Both 24-record batches used more adjusted calls with grouping than with plain entries. Tables~\ref{tab:public-tasks} and~\ref{tab:uncertainty} give per-batch counts and intervals.

\paragraph{Recurring requests.}
Near-per-call clearing gave 11{,}171/13{,}236 identical adjacent requests (84.4\%). Of those, 7{,}479 shared the preceding public action and result. Public-history clearing gave 0/6{,}102 identical adjacent pairs. Of 6{,}192 requests, 921 matched an earlier request, including 899 whose latest match was three calls prior. This lag held for all 102 recurrent requests through call 20, coinciding with 76/637 rereads. In one grouped invoice run, identical requests at calls four and seven yielded a page-one reread and then submission. At call nine, a point lookup recovered the page-one amount and region. The checklist retained only the ID, key and \texttt{unverified} state for that record.

Grouped, count and plain median rereads through call 20 were 3, 7 and 9 (ranges 0--15, 0--17 and 0--17). With all runs still active and short of the target through call 16, counts were 103, 176 and 204 per 480 calls. For database calls alone through call 20 the ratios were 128/475, 237/533 and 272/552. Budget exhaustion among target-reaching runs was 3/30, 2/25 and 1/29.

\clearpage

\end{document}